\documentclass[letterpaper]{article}
\usepackage[preprint]{aaai2027}
\usepackage[hyphens]{url}
\usepackage{graphicx}
\usepackage{natbib}
\usepackage{caption}
\usepackage{booktabs}
\usepackage{amsfonts}
\usepackage{amsmath}
\usepackage{amssymb}
\usepackage{xcolor}
\usepackage{colortbl}
\usepackage{multirow}
\usepackage{bm}
\usepackage{algorithm}
\usepackage{algpseudocode}
\usepackage{array}
\definecolor{PCPHeaderColor}{RGB}{235, 246, 243}
\definecolor{PCPSectionColor}{RGB}{247, 250, 249}
\definecolor{PCPOursColor}{RGB}{228, 248, 232}
\definecolor{PCPAccent}{RGB}{0, 100, 70}

\newcommand{\nada}{--}
\newcommand{\pcpgain}{\textcolor{PCPAccent}{\ensuremath{\uparrow}}}

\title{Beyond Visual Saliency: Physical Consistency-Guided Token Compression for Robust Vision-Language-Action Models}
\author{
Jintao Cheng\textsuperscript{\rm 1},
Haozhe Wang\textsuperscript{\rm 2},
Weibin Li\textsuperscript{\rm 2},
Qiuchi Xiang\textsuperscript{\rm 2},
Yipu Zhang\textsuperscript{\rm 1},\\
Gang Wang\textsuperscript{\rm 4},
Jin Wu\textsuperscript{\rm 3},
Xieyuanli Chen\textsuperscript{\rm 4},
Yunhui Liu\textsuperscript{\rm 4},
Wei Zhang\textsuperscript{\rm 1}\corresponding
}
\affiliations{
\textsuperscript{\rm 1}The Hong Kong University of Science and Technology\\
\textsuperscript{\rm 2}South China Normal University\\
\textsuperscript{\rm 3}University of Science and Technology Beijing\\
\textsuperscript{\rm 4}The Chinese University of Hong Kong
}

\begin{document}

\maketitle

\begin{abstract}

Vision-Language-Action (VLA) models have achieved remarkable success in embodied intelligence by enabling end-to-end robotic control from visual observations and language instructions. However, processing dense visual tokens with billion-parameter backbones incurs substantial inference latency, limiting real-time deployment on resource-constrained robots. Existing training-free token pruning methods, largely adapted from Vision-Language Models (VLMs), rely on visual saliency or text-image alignment to rank token importance. Such visual-centric strategies overlook whether retained observations remain compatible with the robot's intended physical interactions, making token selection vulnerable to observation noise and causing action-critical information to be discarded. To address this issue, we propose \textbf{PCP} (\textbf{P}hysical \textbf{C}onsistency \textbf{P}runing), a training-free token compression framework guided by \textit{physical consistency proxy}, defined as the compatibility between visual observations and future physical interactions. Rather than explicitly modeling physical dynamics, PCP estimates physical consistency through multi-order action-conditioned covariance between projected robot actions and visual tokens, enabling robust and interpretable token selection. Extensive experiments on simulation and real-world benchmarks show that PCP consistently outperforms existing pruning methods, maintains clean-observation performance comparable to the unpruned baseline, and improves robustness under observation noise. It remains nearly lossless even at a 70\% pruning ratio.

\end{abstract}

\begin{figure}[t]
\centering
\includegraphics[width=\columnwidth]{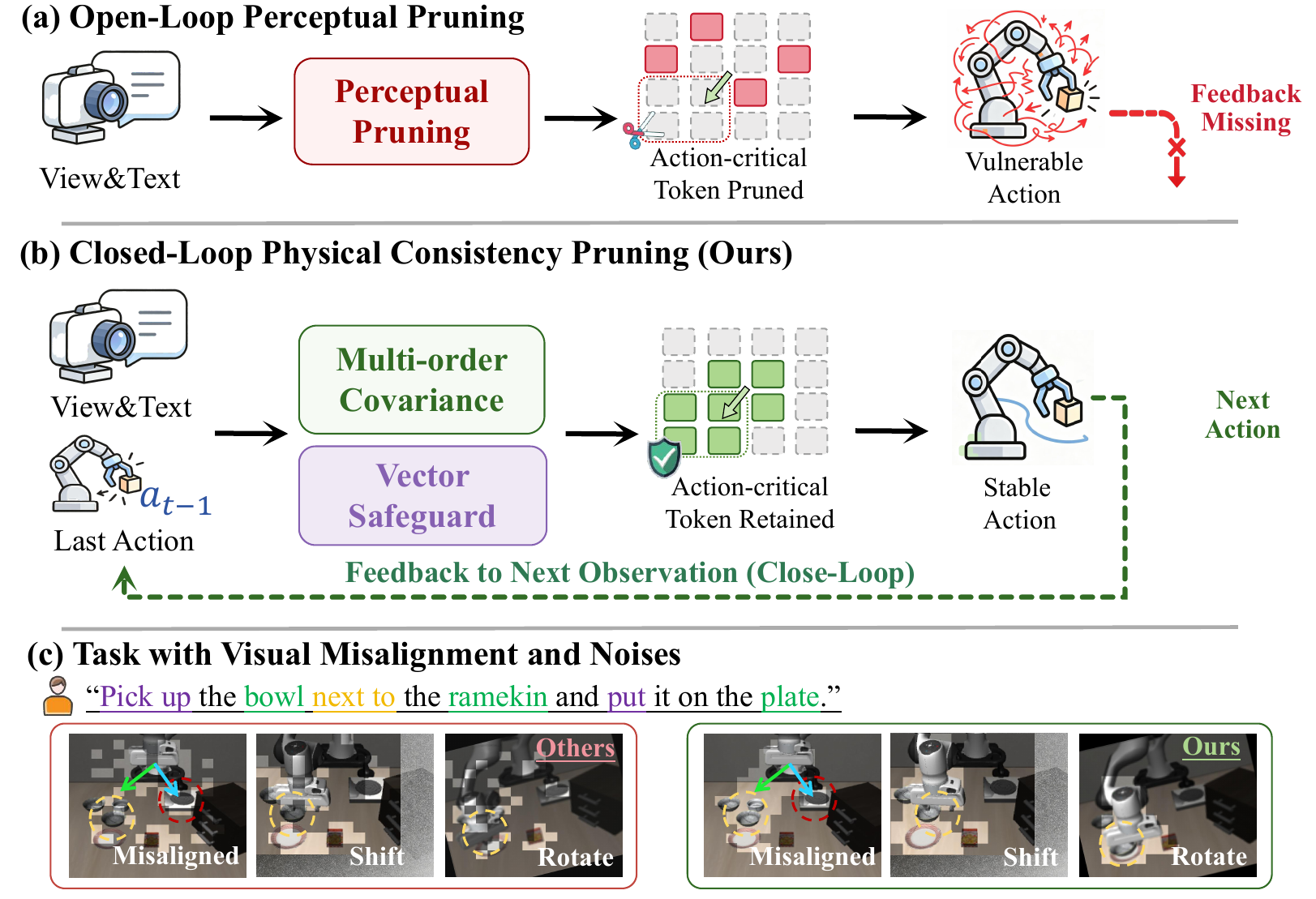}
\caption{ \textbf{Why physical consistency matters.}
(a) Existing open-loop visual token pruning removes action-critical observations under semantic misalignment and visual perturbations, leading to brittle manipulation.
(b) PCP reformulates token pruning using an action-conditioned consistency proxy, preserving action-critical observations through covariance interaction and an action safeguard.
(c) As a result, PCP maintains reliable token selection and robust manipulation under challenging observations.}
\label{fig:1}
\end{figure}

\section{Introduction}
\label{sec:intro}
Vision-Language-Action (VLA) models have recently emerged as powerful foundations for embodied manipulation by enabling robots to ground visual observations and language instructions into physical actions~\cite{brohan2022rt,zitkovich2023rt,kim2024openvla,black2024pi_0,kim2025fine}. However, deploying VLAs in real-world environments remains challenging due to their vulnerability to imperfect observations, including viewpoint variations, object appearance changes, and visual disturbances~\cite{zhang2025gevrm,zhang2025robustvla}. Unlike conventional vision-language tasks, robotic manipulation requires preserving visual information that directly affects future physical interactions. Consequently, visually salient regions are not necessarily action-critical, while seemingly insignificant observations associated with object interaction and motion evolution may determine the success of downstream execution. Once such evidence is discarded during token compression, the resulting decision errors are difficult to recover and may propagate into unsafe or unreliable execution. Therefore, practical VLA inference requires compression criteria that reduce computation without erasing interaction- and safety-relevant observations.

Visual token compression has become an effective approach to reducing the computational cost of VLA inference~\cite{chen2024image,zhang2024sparsevlm,alvar2025divprune,yang2025efficientvla,xu2025vla}, but it introduces an overlooked reliability challenge: inappropriate token removal can directly affect downstream physical decisions. Existing token pruning methods mainly estimate token importance from visual attention, semantic relevance, or vision-language alignment, following an open-loop paradigm where visual evidence is evaluated before action execution. Although recent action-aware approaches incorporate robot states or predicted actions~\cite{pei2025action,wang2025specprune,ye2025token}, actions are typically treated as auxiliary signals to refine pruning strategies rather than explicit constraints for validating token importance. Consequently, visually dominant yet action-irrelevant regions may be preserved, whereas physically critical observations are discarded under perception-target misalignment and visual perturbations, leading to degraded robustness during manipulation, as illustrated in Fig.~\ref{fig:1}.

Motivated by this observation (Fig.~\ref{fig:1}), we use \textbf{physical consistency} as an operational token-selection criterion rather than a full dynamics model. Specifically, it denotes patch-level agreement with task semantics, recent image-space evolution, and the projected direction of the previously executed action. We therefore treat it as an action-conditioned perceptual-consistency proxy for identifying interaction-critical observations. The previous action provides causally available feedback about the local interaction direction and constrains the current visual selection. Cross-validating it with semantic and spatiotemporal evidence yields a more inspectable criterion than purely visual ranking.

Based on this principle, we propose \textbf{Physical Consistency Pruning (PCP)}, a training-free inference-time framework for robust VLA inference that leaves the backbone weights unchanged and complements, rather than replaces, training-time robustness or safety alignment. PCP projects continuous robot actions into the visual token space and estimates physical consistency through a multi-order covariance interaction mechanism over semantic, temporal, and action-related evidence. The first-order covariance captures cross-modal agreement, while the second-order covariance models the persistence and stability of token importance across temporal interactions. Furthermore, PCP introduces an action-alignment safeguard to preserve physically critical observations under perception-target misalignment and visual perturbations, providing an interpretable criterion for robust token selection. Extensive experiments on simulation benchmarks and real-world robotic tasks demonstrate that PCP achieves substantial token reduction while maintaining closed-loop manipulation performance and improving robustness under challenging observations.

Our contributions are summarized as follows:

1. We operationalize \textbf{physical consistency} for VLA token compression as an action-conditioned perceptual proxy that combines task semantics, image-space evolution, and projected action direction.

2. We propose \textbf{Physical Consistency Pruning (PCP)}, a training-free framework that integrates semantic, temporal, and action evidence through action projection and multi-order covariance interaction for reliable token selection. 

3. We develop a fixed-budget action-alignment safeguard and demonstrate that PCP improves inference efficiency, perturbation robustness, and closed-loop reliability across simulation and real-world manipulation tasks.

\section{Related Work}
\label{related}
\subsection{Vision-Language-Action Models and Robust Embodied Intelligence}
VLA models map visual observations and language instructions to robot actions. RT-1 and RT-2 establish scalable control and transfer vision-language knowledge to robotics~\cite{brohan2022rt,zitkovich2023rt}, while OpenVLA provides an open foundation model for manipulation~\cite{kim2024openvla}. Newer systems, including $\pi_0$, $\pi_{0.5}$, and OpenVLA-OFT, improve continuous control through diffusion or action chunking~\cite{black2024pi_0,intelligence2025pi05,kim2025fine}. LIBERO, CALVIN, and VLA-Bench evaluate lifelong, long-horizon, and compositional generalization~\cite{liu2023libero,mees2022calvin,zhang2025vlabench}.

Robust VLA research addresses distribution shift and unsafe behavior. GEVRM uses goal-conditioned visual generation, RobustVLA uses robustness-aware post-training, and SafeVLA adds safety-constrained alignment~\cite{zhang2025gevrm,zhang2025robustvla,zhang2025safevla}. Other work benchmarks perturbations across modalities or improves noise resistance through adaptation~\cite{guo2025robustness,fu2026stablevla}. These studies operate at the policy level. They do not address the inference-time risk that token compression may remove manipulation-critical evidence before action prediction. We focus on this \emph{robustness under compression}.

\subsection{Visual Token Compression for Multimodal and Embodied Models}
Visual token compression lowers multimodal-model cost by retaining task-relevant visual evidence. Existing methods select tokens or regions using attention, text relevance, redundancy, diversity, or spatially coherent task-conditioned anchoring~\cite{chen2024image,zhang2024sparsevlm,alvar2025divprune,zeng2025avam}. These criteria improve perceptual efficiency, but do not determine whether the retained evidence supports physical execution.

\begin{figure*}[t]
    \centering
    \includegraphics[width=\textwidth]{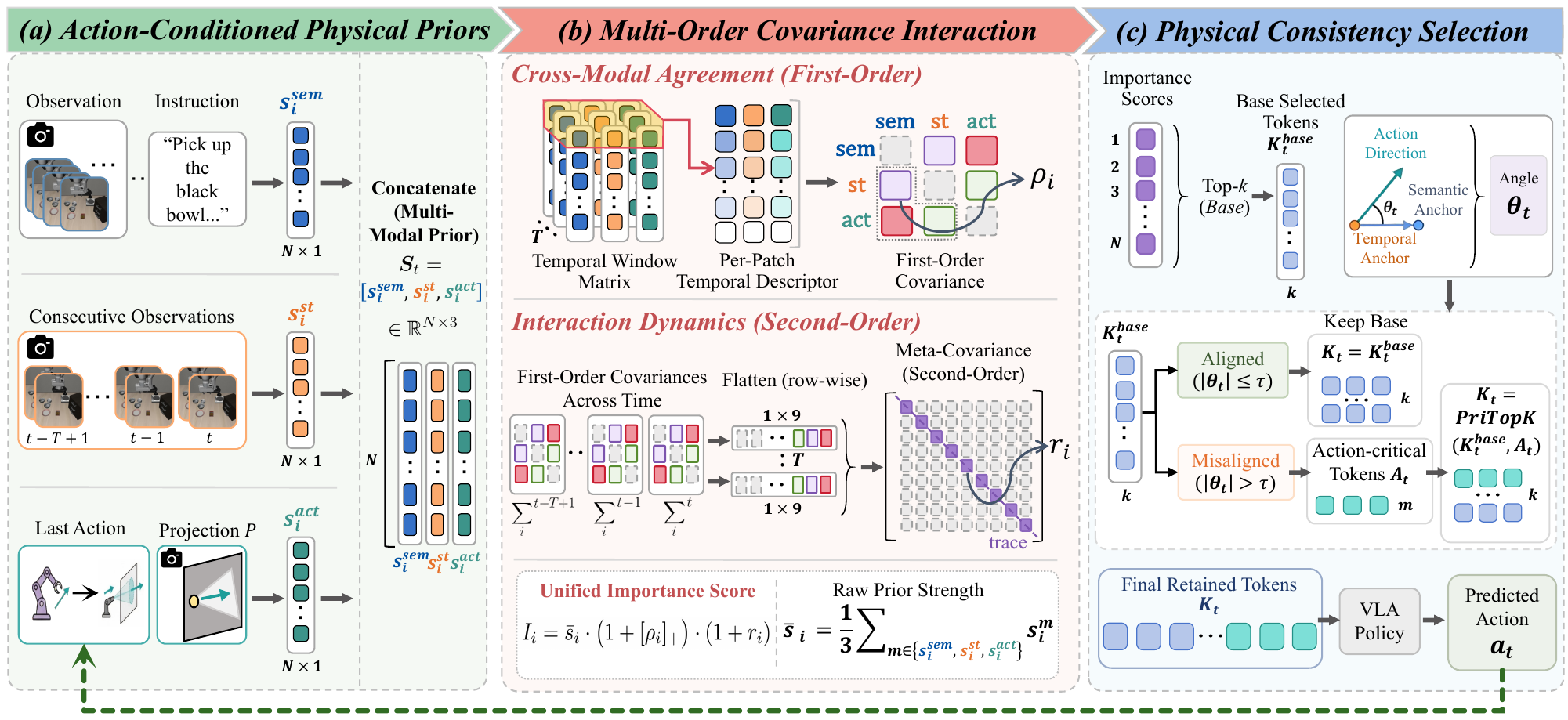}
    \caption{Overview of proposed framework. \textbf{(a)} extracts multi-modal priors from observations, instructions, and past actions. \textbf{(b)} computes cross-modal agreement and interaction dynamics for unified importance scoring. \textbf{(c)} filters task-critical tokens via directional alignment to guide robust action prediction.}
    \label{fig:method}
\end{figure*}

VLA-specific methods use visual structure or activation redundancy~\cite{li2025sp,tan2025think}, task instructions and cross-modal relevance~\cite{yang2025efficientvla,jiang2025better}, or motion, interaction, and action signals~\cite{pei2025action,wang2025specprune,ye2025token,cheng2026training,cheng2026flowpac}. PCP differs by using the previously executed action as an explicit patch-level feedback constraint and modeling the temporal stability of multi-prior agreement, targeting robust token selection under observation perturbations.








\section{Methodology}
\label{sec:method}

\subsection{Overview}
We use \emph{physical consistency} as shorthand for an action-conditioned perceptual-consistency proxy: agreement among task semantics, image-space scene evolution, and the robot's projected execution direction. This proxy does not model contact dynamics or action outcomes. PCP computes it online without training (Fig.~\ref{fig:method}). At step $t$, PCP builds three aligned patch-wise priors from the current visual tokens, instruction, and previous action $\bm{a}_{t-1}$; $\bm{a}_t$ is produced only after pruning. It then measures their historical co-variation and reallocates a fixed token budget when semantic and action cues disagree. The selected tokens enter the unchanged VLA backbone.

\subsection{Action-Conditioned Patch Priors}
\label{sec:prior}
Let $\bm{X}_t=[\bm{x}_{t,1},\ldots,\bm{x}_{t,N}]^\top\in\mathbb{R}^{N\times D}$ be the visual tokens, $\bm{e}_{\mathrm{txt}}\in\mathbb{R}^{D}$ the instruction embedding in the same feature space, and $\bm{c}_i\in\mathbb{R}^2$ the center of patch $i$. We use $\mathcal{N}(\cdot)$ for patch-wise min--max normalization to $[0,1]$, map a constant input vector to the neutral score $1/2$, and use $\epsilon>0$ as a numerical stabilizer. The three priors answer \emph{what} is instruction-relevant, \emph{where} interaction evolves, and \emph{where} execution is directed.

\paragraph{Semantic prior.}
Using $L_2$-normalized visual features $\bar{\bm{X}}_t$ and instruction embedding $\bar{\bm{e}}_{\mathrm{txt}}$, we compute
\begin{equation}
\bm{s}^{\mathrm{sem}}
=\mathcal{N}\!\left[
\operatorname{sigm}\!\left(
\bar{\bm{X}}_t\bar{\bm{e}}_{\mathrm{txt}}
\right)
\right].
\label{eq:sem}
\end{equation}
Here $\operatorname{sigm}$ is the sigmoid function. The dedicated subscript distinguishes this scale from the temporal-window length $T$ and the alignment threshold $\theta_0$ used below. This prior is informative but can drift toward distractors under corruption.

\paragraph{Spatiotemporal prior.}
Manipulation regions usually exhibit local change across successive observations. For $t>1$, let $\bm{d}_t=\operatorname{grid}(\|\bm{X}_t-\bm{X}_{t-1}\|_{\mathrm{row}})$, $\mathcal{W}_t=\{\max(2,t-T+1),\ldots,t\}$, and $L_t=|\mathcal{W}_t|$. PCP suppresses isolated feature fluctuations using

\begin{equation}
\bm{H}_t
=\frac{1}{L_t}\sum_{\ell\in\mathcal{W}_t}
\mathcal{G}(\bm{d}_\ell),
\label{eq:temporal}
\end{equation}
where $ \mathcal{G}$ denotes a fixed \(3\times3\) Gaussian smoothing operator. Averaging the latest $L_t\leq T$ smoothed difference maps uses the same window length as the covariance histories. We set $\bm{s}^{\mathrm{st}}=\mathcal{N}(\operatorname{vec}(\bm{H}_t))$ to localize sustained image-space evolution. At the first step, where $\bm{X}_{t-1}$ is unavailable, PCP uses the neutral spatiotemporal prior $\bm{s}^{\mathrm{st}}=\tfrac{1}{2}\bm{1}_N$ and initializes the history; because this term is then constant across patches, the warm-up ranking remains determined by the available non-neutral evidence.

\paragraph{Projected-action prior.}
Let $\bm{P}_t\in\mathbb{R}^{2\times3}$ be the calibrated local image Jacobian and $\bm{a}_{t-1}^{\mathrm{tr}}\in\mathbb{R}^3$ the last executed translational command. The Jacobian is constant for a static camera and updated from the current camera geometry and reference state for a moving camera. When the previous action is available, let $g_t=\|\bm{P}_t\bm{a}_{t-1}^{\mathrm{tr}}\|_2$ and project its direction as $\hat{\bm{v}}_t=\bm{P}_t\bm{a}_{t-1}^{\mathrm{tr}}/(g_t+\epsilon)$; otherwise, set $g_t=0$ and $\hat{\bm{v}}_t=\bm{0}$. Let $\bm{p}_{\mathrm{st}}=\operatorname{Anchor}(\bm{s}^{\mathrm{st}})$ denote the center of its dominant response region (with a weighted-center fallback), and let $\hat{\bm{r}}_{t,i}=(\bm{c}_i-\bm{p}_{\mathrm{st}})/(\|\bm{c}_i-\bm{p}_{\mathrm{st}}\|_2+\epsilon)$ be the normalized direction from this anchor to patch $i$. Patch $i$ is scored by regularized angular agreement:
\begin{equation}
s_i^{\mathrm{act}}
=\frac{1}{2}\!\left(
1+\operatorname{clip}\!\left[
\hat{\bm{r}}_{t,i}^{\top}\hat{\bm{v}}_t,-1,1
\right]\right).
\label{eq:action}
\end{equation}
Equation~\ref{eq:action} maps the clipped inner product of two normalized directions to $[0,1]$. We intentionally discard action magnitude because its scale varies across policies and action chunks; $g_t$ is used only to detect degenerate motion, while the prior represents an action-aligned angular region rather than instantaneous speed. If $g_t\leq\epsilon$, PCP sets $\bm{s}^{\mathrm{act}}=\tfrac{1}{2}\bm{1}_N$ and disables the later safeguard. Thus, by construction, all three priors lie in $[0,1]$: the semantic and spatiotemporal priors through $\mathcal{N}$, and the action prior through the affine angular map. We stack them as $\bm{S}_t=[\bm{s}^{\mathrm{sem}},\bm{s}^{\mathrm{st}},\bm{s}^{\mathrm{act}}]\in\mathbb{R}^{N\times3}$.

\subsection{Robust Multi-Order Covariance Interaction}
\label{sec:cov}
A direct sum can be dominated by one corrupted cue. PCP instead tests cross-modal support over time. For each fixed image-grid location $i$, $\bm{V}_i^t\in\mathbb{R}^{T\times3}$ stacks the corresponding rows of $\bm{S}$ over the latest $T$ observations: rows index time, while the three columns index semantic, spatiotemporal, and action priors. This fixed-grid construction requires no optical flow or learned correspondence, but assumes approximate grid alignment within the short temporal window.

\paragraph{First-order agreement.}
Let $\widetilde{\bm{V}}_i^t$ be column-centered. Its sample covariance is $\bm{\Sigma}_i^t=(\widetilde{\bm{V}}_i^t)^\top\widetilde{\bm{V}}_i^t/(T-1)\in\mathbb{R}^{3\times3}$. We form $\bm{D}_i^t=\operatorname{Diag}(\operatorname{diag}(\bm{\Sigma}_i^t))+\epsilon\bm{I}_3$ and the correlation matrix $\bm{R}_i^t=(\bm{D}_i^t)^{-1/2}\bm{\Sigma}_i^t(\bm{D}_i^t)^{-1/2}\in\mathbb{R}^{3\times3}$. Thus, column centering removes per-modality offsets and $\bm{D}_i^t$ performs variance normalization; together with the $[0,1]$ prior ranges, this prevents a modality's numerical scale from dominating the pairwise coefficients. With $\mathcal{C}=\{(\mathrm{sem},\mathrm{st}),(\mathrm{sem},\mathrm{act}),(\mathrm{st},\mathrm{act})\}$, agreement is
\begin{equation}
\rho_i
=\frac{1}{|\mathcal{C}|}\sum_{(p,q)\in\mathcal{C}}(\bm{R}_i^t)_{pq}.
\label{eq:first_order_score}
\end{equation}
A large $\rho_i$ indicates that multiple priors co-vary at location $i$ over the same temporal window, rather than one prior being independently large.

\paragraph{Second-order dynamics.}
First-order agreement summarizes co-variation within one window but not its persistence across windows. We therefore store $\bm{z}_i^\ell=\operatorname{vec}(\bm{\Sigma}_i^\ell)\in\mathbb{R}^9$ in a FIFO history of at most $T$ valid covariance vectors and, once at least three are available, compute $\bm{\Omega}_i^t=\operatorname{Cov}(\{\bm{z}_i^\ell\})\in\mathbb{R}^{9\times9}$. Because this short history may be rank-deficient, $\bm{\Omega}_i^t$ is symmetrized and its eigenvalues are floored by $\epsilon$. Its trace $q_i=\operatorname{tr}(\bm{\Omega}_i^t)$ measures the dispersion of the recent multi-prior covariance structure. We convert low dispersion into the stability score $r_i=1-\mathcal{N}(\bm{q})_i$, so persistent interaction patterns receive larger values. We combine it with the instantaneous multi-prior support $\bar{s}_i=(s_i^{\mathrm{sem}}+s_i^{\mathrm{st}}+s_i^{\mathrm{act}})/3$:

\begin{equation}
I_i=\bar{s}_i\bigl(1+[\rho_i]_+\bigr)(1+r_i),
\label{eq:importance}
\end{equation}
where $[x]_+=\max(x,0)$. The multiplicative form anchors two complementary bonuses to the current multi-prior support: positive cross-modal agreement and a stable covariance history independently increase the score. Less stable patterns receive smaller second-order bonuses, while one weak cue does not erase support from the others. Until the history reaches $T$ observations, PCP uses $\bar{s}_i$ alone; the safeguard below handles severe semantic--action mismatch. With fixed history length and covariance dimension, scoring costs $O(NT)$, or $O(N)$ for fixed $T$.

\subsection{Physical Consistency-Guided Selection}
\label{sec:select}
The covariance score supplies the default ranking, but semantic drift can still exclude the action-aligned region. Let $\bm{p}_{\mathrm{sem}}=\operatorname{Anchor}(\bm{s}^{\mathrm{sem}})$ and $\hat{\bm{d}}_t=(\bm{p}_{\mathrm{sem}}-\bm{p}_{\mathrm{st}})/(\|\bm{p}_{\mathrm{sem}}-\bm{p}_{\mathrm{st}}\|_2+\epsilon)$. PCP measures the mismatch between semantic displacement and projected execution direction as
\begin{equation}
\theta_t=\arccos\!\left(
\operatorname{clip}(\hat{\bm{d}}_t^\top\hat{\bm{v}}_t,-1,1)
\right).
\label{eq:angle}
\end{equation}

Let $\alpha\in(0,1]$ be the retention ratio, $K=\lfloor N\alpha\rfloor$ the retention budget, and $\eta\in[0,1]$ the action-priority fraction, giving the fixed quota $m=\lceil\eta K\rceil$. Define $\mathcal{A}_t=\operatorname{Top}_m(\bm{s}^{\mathrm{act}})$ and let $\overline{\mathcal{A}}_t$ be its complement. We fill the other slots with $\mathcal{R}_t=\operatorname{Top}_{K-m}(\bm{I}_{\overline{\mathcal{A}}_t})$. To make the degenerate case explicit, define $h_t=[g_t>\epsilon][\|\bm{p}_{\mathrm{sem}}-\bm{p}_{\mathrm{st}}\|_2>\epsilon]$:
\begin{equation}
\mathcal{K}_t=
\begin{cases}
\operatorname{Top}_K(\bm{I}), & h_t=0\ \text{or}\ \theta_t<\theta_0,\\[2pt]
\mathcal{A}_t\cup\mathcal{R}_t, & h_t=1\ \text{and}\ \theta_t\geq\theta_0.
\end{cases}
\label{eq:mode}
\end{equation}

We use $\eta=0.3$ and set $\theta_0$ to $45^\circ$ for OpenVLA-OFT and $30^\circ$ for DreamVLA; these values are shared across all tasks, perturbations, and retention ratios for each backbone. Missing feedback, near-zero projected motion, or an undefined displacement direction uses the default branch. Thus mismatch changes \emph{which} patches survive, not \emph{how many}: because $\mathcal{R}_t$ is selected outside $\mathcal{A}_t$, $|\mathcal{K}_t|=K$ in both branches. For multi-view inputs, PCP applies the same procedure and retention ratio independently to each view.

\begin{table*}[!t]
\centering
\fontsize{6.2}{7.2}\selectfont
\renewcommand{\arraystretch}{0.92}
\setlength{\tabcolsep}{1.4pt}

\resizebox{0.9\textwidth}{!}{%
\begin{tabular}{l cccccc !{\vrule width 0.8pt} ccccccc}
\toprule[1.2pt]
\multirow{2}{*}{\textbf{Method}} &
\multicolumn{6}{c!{\vrule width 0.8pt}}{\textbf{Clean}} &
\multicolumn{7}{c}{\textbf{Observation Perturbations}} \\
\cmidrule(lr){2-7}\cmidrule(lr){8-14}
& Spa. & Obj. & Goal & Long & \textbf{Avg.}$\uparrow$ & Lat. $\downarrow$
& Shift & Rot. & Color & Occ. & Erase & \textbf{Avg.}$\uparrow$ & \textbf{CRS}$\uparrow$ \\
\midrule
\multicolumn{14}{l}{\textit{Embodied VLA models}} \\
$\pi_0$~\cite{black2024pi_0} & 96.8 & 98.8 & 95.8 & 85.2 & 94.2 & \nada & 31.2 & 49.5 & 78.5 & 88.3 & 85.2 & 66.5 & 78.0 \\
OpenVLA~\cite{kim2024openvla} & 84.7 & 88.4 & 79.2 & 53.7 & 76.5 & \nada & 25.4 & 41.6 & 48.5 & 75.5 & 73.6 & 47.9 & 58.9 \\
RobustVLA~\cite{zhang2025robustvla} & \nada & \nada & \nada & \nada & \nada & \nada & 42.1 & 82.6 & 95.6 & 95.7 & 96.9 & 82.5 & \nada \\
RobustVLA-C~\cite{zhang2025robustvla} & \nada & \nada & \nada & \nada & \nada & \nada & 41.1 & 82.8 & 92.3 & 95.5 & 96.5 & 82.2 & \nada \\
\midrule
\multicolumn{14}{l}{\textit{Unpruned baseline VLA model}} \\
OpenVLA-OFT~\cite{kim2025fine} & 98.6 & 98.2 & 96.6 & 94.8 & 97.1 & 121.42 & 40.2 & 75.1 & 95.9 & 95.2 & 96.4 & 80.6 & 88.1 \\
\midrule
\multicolumn{14}{l}{\textit{Training-free pruning: retain 70\% tokens}} \\
FastV~\cite{chen2024image} & 96.8 & 96.8 & 95.4 & 89.0 & 94.5 & \textbf{95.61} & 37.8 & 77.3 & 95.2 & 95.0 & 71.0 & 75.3 & 83.8 \\
VLA-ADP~\cite{pei2025action} & \textbf{98.8} & 98.0 & 96.8 & 92.4 & 96.5 & 107.45 & 43.8 & 76.3 & \underline{95.5} & 93.5 & 94.5 & 80.7 & 87.9 \\
\textbf{PCP} & \underline{98.2} & \textbf{99.8}\pcpgain & \textbf{98.6}\pcpgain & \textbf{96.6}\pcpgain & \textbf{98.3}\pcpgain & 97.14 & \textbf{47.4}\pcpgain & \textbf{83.5}\pcpgain & \textbf{96.2}\pcpgain & \textbf{96.4}\pcpgain & \textbf{96.6}\pcpgain & \textbf{84.0}\pcpgain & \textbf{90.6} \\
\textcolor{gray}{\quad w/o Cov.} & 98.0 & \underline{99.0} & \underline{98.2} & \underline{95.6} & \underline{97.7} & \underline{96.57} & \underline{45.8} & \underline{77.4} & \underline{95.5} & \underline{95.7} & \underline{94.9} & \underline{81.9} & \underline{89.1} \\
\midrule
\multicolumn{14}{l}{\textit{Training-free pruning: retain 50\% tokens}} \\
FastV~\cite{chen2024image} & 95.2 & 94.4 & 94.2 & 87.6 & 92.9 & 90.61 & 36.5 & \underline{77.1} & 95.6 & 94.0 & 70.1 & 74.7 & 82.8 \\
VLA-Cache~\cite{xu2025vla} & \underline{98.0} & 97.0 & \underline{97.8} & \underline{94.6} & \underline{96.9} & 97.14 & 40.9 & 77.0 & \underline{95.8} & \underline{94.5} & 93.8 & \underline{80.4} & \underline{87.9} \\
VLA-ADP~\cite{pei2025action} & \textbf{99.2} & \underline{98.0} & 96.6 & 91.6 & 96.4 & 98.72 & 40.8 & 74.5 & 93.8 & 94.1 & \underline{94.3} & 79.5 & 87.1 \\
\textbf{PCP} & 97.8 & \textbf{99.8}\pcpgain & \textbf{98.0}\pcpgain & \textbf{95.6}\pcpgain & \textbf{97.8}\pcpgain & \underline{89.94} & \textbf{47.8}\pcpgain & \textbf{82.2}\pcpgain & \textbf{96.4}\pcpgain & \textbf{96.5}\pcpgain & \textbf{96.5}\pcpgain & \textbf{83.9}\pcpgain & \textbf{90.3} \\
\textcolor{gray}{\quad w/o Cov.} & 96.4 & 97.8 & 95.8 & 92.4 & 95.6 & \textbf{89.37} & \underline{43.9} & 75.1 & 92.4 & 93.3 & 92.9 & 79.5 & 86.8 \\
\midrule
\multicolumn{14}{l}{\textit{Training-free pruning: retain 30\% tokens}} \\
FastV~\cite{chen2024image} & 89.4 & 81.0 & 86.6 & 78.0 & 83.8 & 80.81 & 34.9 & 70.0 & \underline{93.3} & 92.0 & 67.8 & 71.6 & 77.2 \\
VLA-ADP~\cite{pei2025action} & \textbf{97.6} & \underline{98.0} & \textbf{97.4} & 88.6 & \underline{95.4} & 89.94 & 39.4 & \underline{72.2} & 92.9 & \underline{93.3} & \underline{93.5} & \underline{78.3} & \underline{86.0} \\
\textbf{PCP} & \underline{97.2} & \textbf{99.2}\pcpgain & \textbf{97.4}\pcpgain & \textbf{94.8} & \textbf{97.2}\pcpgain & \underline{80.41} & \textbf{44.0}\pcpgain & \textbf{78.1}\pcpgain & \textbf{94.8} & \textbf{94.5} & \textbf{94.4} & \textbf{81.2}\pcpgain & \textbf{88.5} \\
\textcolor{gray}{\quad w/o Cov.} & 96.4 & 97.2 & 97.2 & \underline{89.0} & 95.0 & \textbf{79.84} & \underline{40.4} & \underline{72.2} & 89.9 & 90.3 & 90.5 & 76.7 & 84.9 \\
\bottomrule[1.2pt]
\end{tabular}}
\caption{\textbf{LIBERO accuracy, efficiency, and robustness.} Success (\%), latency (ms), and clean--robust score (CRS). OpenVLA-OFT is the unpruned backbone baseline. \textbf{Bold}/\underline{underline}: best/second-best within each retention ratio, including the gray ablation. \pcpgain marks PCP success above unpruned OpenVLA-OFT; dashes denote unavailable results.}
\label{tab:libero_clean_robustness}
\end{table*}

\section{Experiments}

\subsection{Experimental Setup}
We evaluate PCP with OpenVLA-OFT~\cite{kim2025fine} on LIBERO~\cite{liu2023libero} and DreamVLA~\cite{zhang2025dreamvla} on CALVIN ABC-D~\cite{mees2022calvin}. Following RobustVLA~\cite{zhang2025robustvla}, we apply image shift, rotation, color jitter, occlusion, and erasing to both observation views only at test time. Each perturbation is sampled once per episode and held fixed throughout the rollout. We further evaluate an unpruned $\pi_{0.5}$~\cite{intelligence2025pi05} and its compressed variants on a real robot. Simulation latency is measured end to end on one NVIDIA A100 and includes prior construction, covariance interaction, and token selection. More details are provided in the Supplementary Material.

In addition to reporting clean and perturbed success rates separately, we use their harmonic mean as a compact measure of joint performance:
\begin{equation}
\small
\operatorname{CRS}=
\frac{2S_m^{\mathrm{clean}}\bar{S}_m^{\mathrm{noise}}}
{S_m^{\mathrm{clean}}+\bar{S}_m^{\mathrm{noise}}}.
\end{equation}
This score is high only when a method maintains both clean accuracy and robustness under perturbations. We report CRS only as a supplementary summary and keep the original success rates as the primary evaluation.

\subsection{Main Results}

\paragraph{Clean performance and efficiency.}
PCP maintains clean-task performance comparable to unpruned OpenVLA-OFT across the evaluated retention budgets(Tab.~\ref{tab:libero_clean_robustness}). At $30\%$ retention, it maintains $97.2\%$ success versus $97.1\%$ unpruned, while cutting latency from $121.42$ to $80.41$\,ms ($1.51\times$ speedup). Thus, aggressive compression preserves clean task performance.

\paragraph{Robustness under observation perturbations.}
PCP's margin grows under corruption. At $50\%$ retention, it leads the strongest competitor by $0.9$\%  on clean inputs but by $3.5$\% across five perturbations. Its clean-to-perturbed gap is also smaller ($13.9$ versus at least $16.5$\%), and its CRS is highest at every budget. This larger robust margin is consistent with temporal and action evidence reducing reliance on corrupted visual saliency.

\begin{figure}[!t]
\centering
\includegraphics[width=\columnwidth]{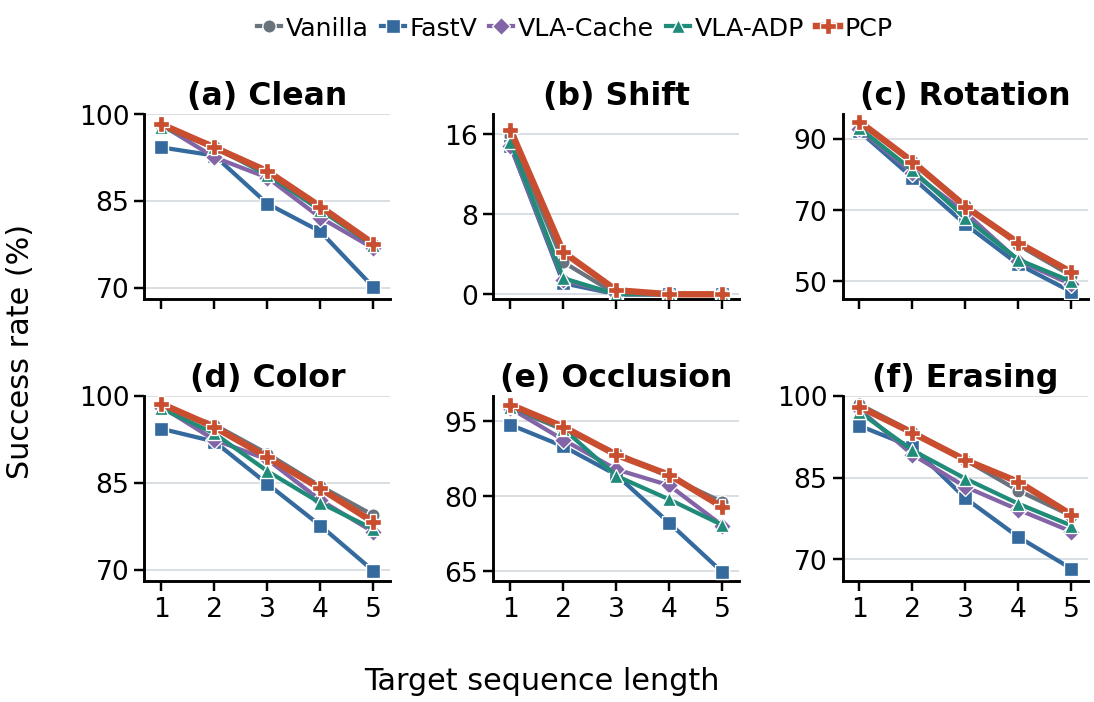}
\captionsetup{justification=raggedright,singlelinecheck=false}
\caption{\textbf{Robust long-horizon manipulation under observation perturbations.}
At $50\%$ retention, PCP most closely tracks the unpruned DreamVLA policy as target sequence length increases.}
\label{fig:calvin_keep50_robustness}
\end{figure}

\paragraph{Long-horizon closed-loop robustness.}
On CALVIN, PCP remains within $0.02$ Avg. Len. of unpruned DreamVLA under every perturbation and is the closest compressed policy in four of five conditions at $50\%$ retention. Under erasing, its target-5 success exceeds FastV by $9.9$\%. Shift remains difficult for all policies; PCP limits compression-induced drift rather than eliminating backbone failures (Fig.~\ref{fig:calvin_keep50_robustness}). Per-length results are provided in the Supplementary Material.

\subsection{Ablation Studies}

\begin{table}[!t]
\centering
\scriptsize
\renewcommand{\arraystretch}{0.98}
\setlength{\tabcolsep}{1.8pt}

\resizebox{\columnwidth}{!}{%
\begin{tabular}{l c c c c}
\toprule[1.0pt]
\textbf{Variant} & \textbf{Clean Avg.}$\uparrow$ & \textbf{CRS}$\uparrow$ & \textbf{Latency (ms)}$\downarrow$ & \textbf{Perturb. Avg.}$\uparrow$ \\
\midrule
\textbf{Full PCP} & \textbf{97.8} & \textbf{90.3} & 89.94 & \textbf{83.9} \\
\midrule
\multicolumn{5}{l}{\textit{Component ablation}} \\
No first-order covariance & 96.3 & 88.8 & 89.77 & 82.3 \\
No second-order covariance & 97.0 & 88.6 & 89.82 & 81.6 \\
No covariance & 95.6 & 86.8 & \textbf{89.37} & 79.5 \\
No vector safeguard & 96.9 & \underline{89.4} & 89.61 & \underline{83.0} \\
\midrule
\multicolumn{5}{l}{\textit{Action-feedback integrity}} \\
No action feedback & 95.8 & 85.6 & \underline{89.47} & 77.3 \\
Shuffled action & 94.2 & 83.7 & 89.94 & 75.3 \\
Delayed action ($\bm{a}_{t-4}$) & \underline{97.3} & 86.2 & 89.94 & 77.4 \\
Random projection & 94.8 & 84.1 & 89.94 & 75.5 \\
\bottomrule[1.0pt]
\end{tabular}}
\caption{\textbf{PCP ablation with OpenVLA-OFT on LIBERO at $50\%$ retention.} Full PCP matches Tab.~\ref{tab:libero_clean_robustness}. \textbf{Bold} and \underline{underlined} values indicate the best and second-best results, respectively.}
\label{tab:ablation}
\end{table}

Tab.~\ref{tab:ablation} reveals that the two covariance orders are complementary. Perturbed success decreases from $83.9\%$ to $82.3\%$ without first-order covariance and to $81.6\%$ without second-order covariance; removing both further reduces it to $79.5\%$. The stronger degradation without the second-order term is consistent with its intended role of filtering transient visual responses. The vector safeguard provides a smaller, complementary benefit by reserving tokens along the action-supported path.

Action feedback helps only when it matches the current observation. Without action feedback, perturbed success decreases from $83.9\%$ to $77.3\%$; shuffling the action further reduces it to $75.3\%$, even though clean success remains at $94.2\%$. Delayed and random feedback exhibit the same pattern. All variants retain the same number of tokens: shuffled, delayed, and random feedback execute the full PCP path at the same latency, while missing feedback saves only $0.47$\,ms by skipping action-conditioned selection. The accuracy gap therefore reflects action--observation alignment rather than extra tokens or material computation.

\subsection{Physical Consistency Analysis}

\begin{figure}[!t]
\centering
\includegraphics[width=\columnwidth]{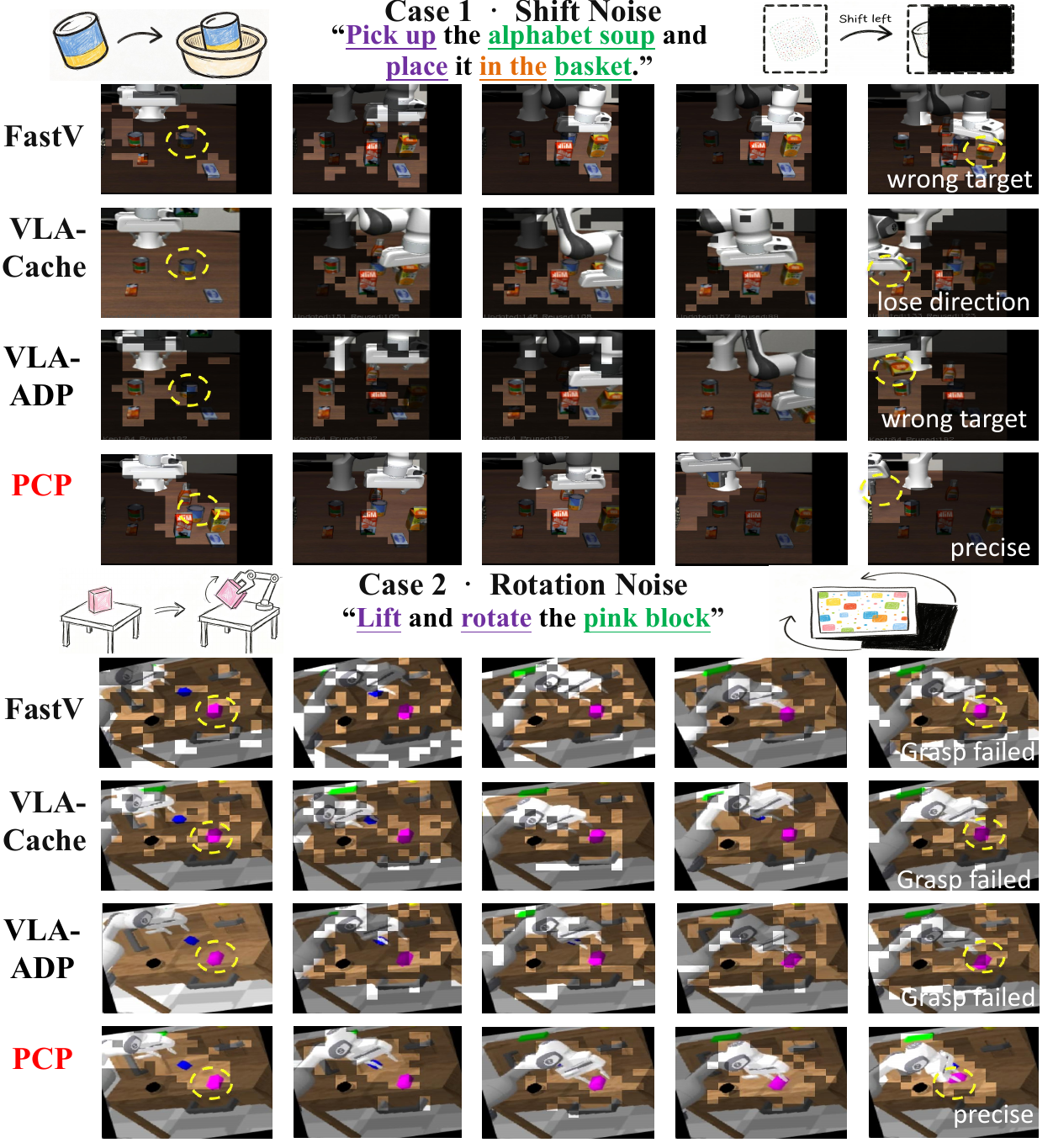}
\caption{\textbf{Representative cross-method pruning cases.} PCP retains target- and interaction-relevant patches on LIBERO and CALVIN under the same token budget.}
\label{fig:pruning_comparison_detail}
\end{figure}

\begin{figure*}[!t]
\centering
\includegraphics[width=\textwidth]{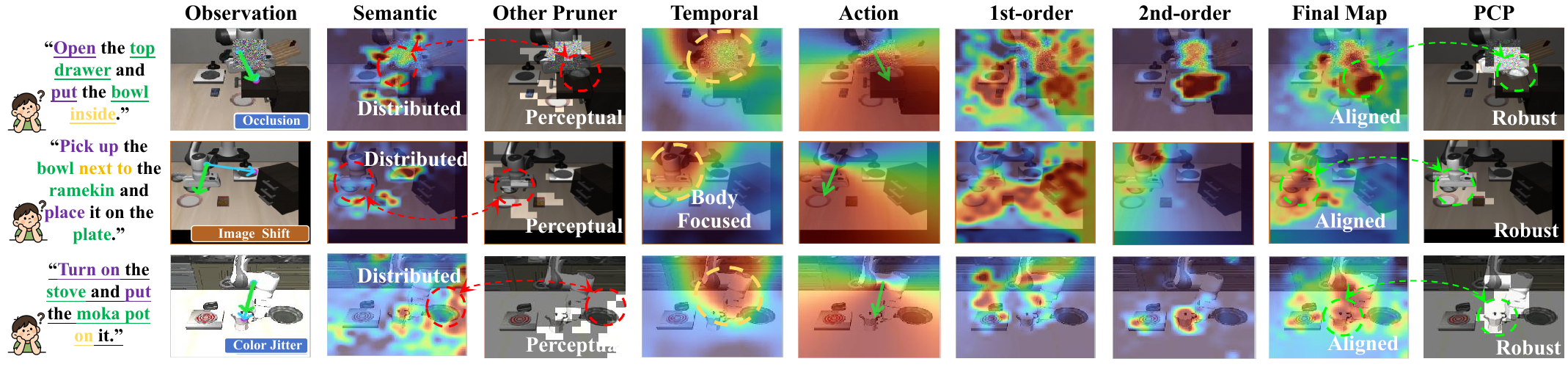}
\caption{\textbf{Physical-consistency formation.} A semantic-only ranking follows corruption-induced responses, whereas PCP consolidates semantic, temporal, and action support under the same token budget.}
\label{fig:pruning_comparison}
\end{figure*}

\begin{figure}[!t]
\centering
\includegraphics[width=\columnwidth, height=0.5\columnwidth]{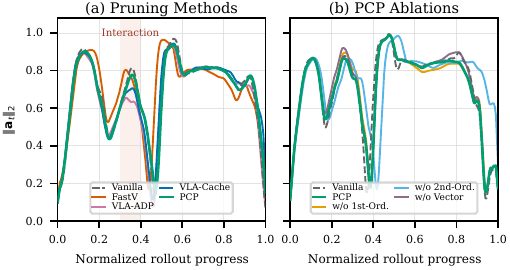}
\caption{\textbf{Closed-loop action evolution.} Pruners and PCP ablations versus the unpruned trajectory; shading marks interaction.}
\label{fig:pcp_action_trajectory}
\end{figure}

\paragraph{Closed-loop action consistency.}
Fig.~\ref{fig:pcp_action_trajectory} provides a behavior-level explanation for the aggregate results. PCP follows the unpruned action evolution through the interaction stage, whereas competing pruners deviate as manipulation begins; removing second-order dynamics causes the clearest deviation among the component ablations. This alignment connects token selection to control behavior and is consistent with the CALVIN finding that PCP limits compression-induced drift over long horizons.

\paragraph{Physical consistency beyond perceptual ranking.}
Tab.~\ref{tab:module_contribution} separates two questions that a perceptual ranking alone cannot answer: whether physical evidence changes which tokens survive and whether those changes improve control. We use $\mathcal{K}_{\mathrm{per}}=\operatorname{Top}_K((\bm{s}^{\mathrm{sem}}+\bm{s}^{\mathrm{st}})/2)$ as the common reference, then introduce the action safeguard, covariance interaction, or both without changing $K$. Token change, $1-|\mathcal{K}_{\mathrm{per}}\cap\mathcal{K}_v|/K$, measures how strongly each path revises the perceptual selection, while $\Delta$SR tests whether that revision is behaviorally useful. Their joint comparison avoids treating a different token set, by itself, as evidence that the consistency proxy improves control.

\paragraph{Visualization of the consistency proxy.}
Fig.~\ref{fig:pruning_comparison} illustrates the same mechanism at token level. Under perturbations, semantic responses spread toward visually salient but control-irrelevant regions, whereas temporal and action evidence remain concentrated around the ongoing interaction. Covariance interaction relatively favors patches with current cross-modal support and stable histories, redirecting the fixed budget toward the manipulation path. The complete-method examples in Fig.~\ref{fig:pruning_comparison_detail} show that this behavior persists beyond the isolated priors.

\begin{table}[!t]
\centering
\scriptsize
\renewcommand{\arraystretch}{1.0}
\setlength{\tabcolsep}{3.0pt}
\begin{tabular*}{\columnwidth}{@{\extracolsep{\fill}} l c c c c}
\toprule[1.0pt]
\multirow{2}{*}{\textbf{Variant}} &
\multicolumn{2}{c}{\textbf{Token Change (\%)}} &
\multicolumn{2}{c}{\textbf{$\Delta$SR (\%)}} \\
\cmidrule(lr){2-3}\cmidrule(lr){4-5}
& Clean & Pert. & Clean & Pert. \\
\midrule
Perceptual baseline & 0.0 & 0.0 & 0.0 & 0.0 \\
$+$ Action \& safeguard & \textbf{35.9} & 33.1 & 7.4 & 6.3 \\
$+$ Action \& covariance & 33.1 & \textbf{36.7} & \underline{7.8} & \underline{10.4} \\
Full PCP & \underline{34.4} & \underline{34.3} & \textbf{9.0} & \textbf{10.8} \\
\bottomrule[1.0pt]
\end{tabular*}
\caption{\textbf{Contribution beyond perceptual-only ranking at $30\%$ retention.} Token change and $\Delta$SR are measured relative to the semantic--temporal reference. Pert. averages five disturbances.}
\label{tab:module_contribution}
\end{table}

\begin{figure}[!t]
\centering
\includegraphics[width=\columnwidth]{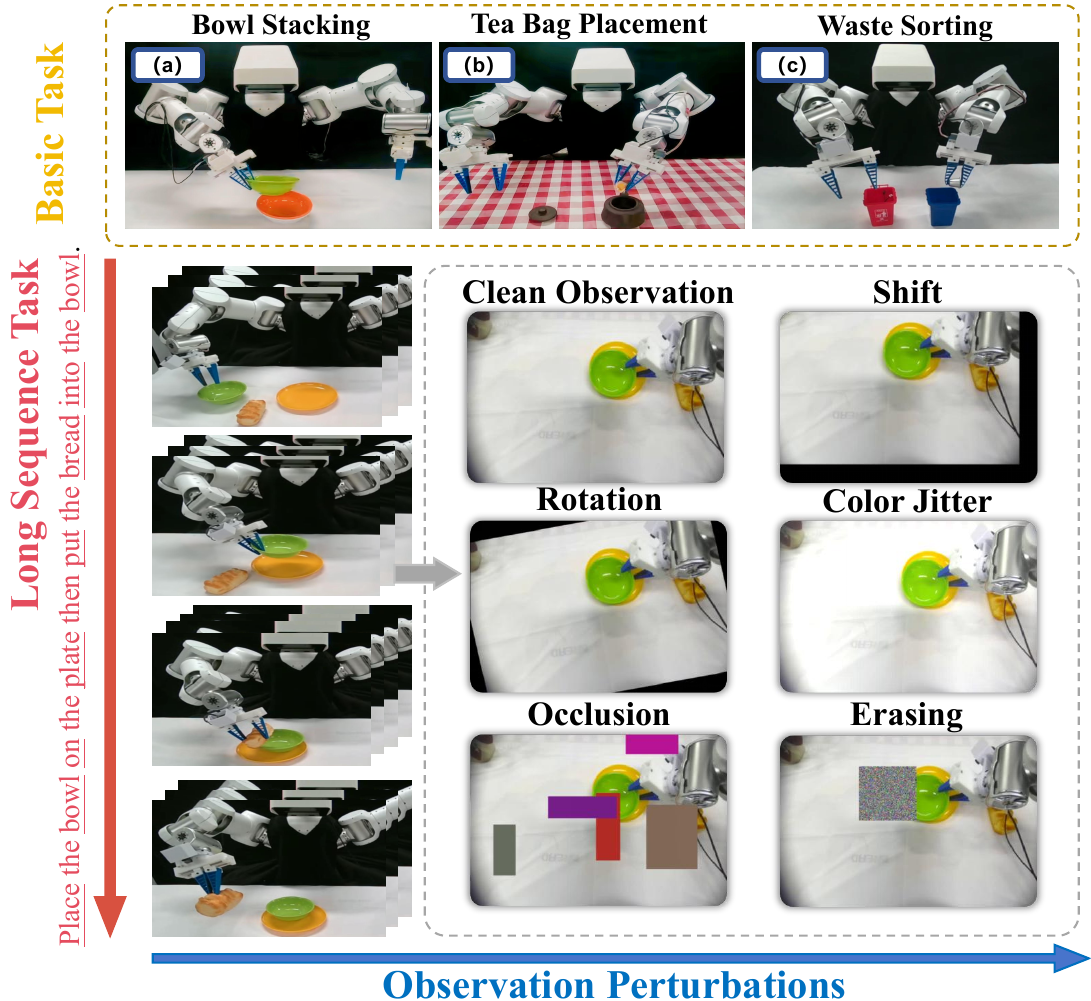}
\caption{\textbf{Real-world tasks and perturbations.} Three basic tasks and Bread-Long under five visual disturbances.}
\label{fig:realworld_tasks_noise}
\end{figure}

\subsection{Real-World Robot Evaluation}
We evaluate whether the simulation trends transfer to camera calibration, robot dynamics, and physical execution on a dual-arm platform (Fig.~\ref{fig:realworld_tasks_noise}). Across three tasks with 25 trials per task, PCP raises the average success rate from $32.0\%$ to $36.0\%$ relative to unpruned $\pi_{0.5}$, while reducing latency from $120.6$--$125.2$\,ms to $81.5$--$83.7$\,ms (Tab.~\ref{tab:real_world_experiments}(a)). FastV and VLA-ADP are also faster than the unpruned policy, but reduce its average success rate. These results show that PCP preserves the efficiency benefit of compression without trading away aggregate task success.

Bread-Long further evaluates robustness over a two-stage physical interaction under five visual perturbations. Across 20 trials per perturbation, PCP improves average success from $45.0\%$ to $54.0\%$, with improvements in four conditions and matched performance under rotation (Tab.~\ref{tab:real_world_experiments}(b)). This hardware result is consistent with the robustness trend observed in simulation.

\begin{table}[!t]
\centering
\scriptsize
\renewcommand{\arraystretch}{1.0}

\textbf{(a) Real-world accuracy and latency.}

\vspace{2pt}
\setlength{\tabcolsep}{2.0pt}
\resizebox{\columnwidth}{!}{
\begin{tabular}{l cccc ccc}
\toprule[1.2pt]
\multirow{2}{*}{\textbf{Method}} &
\multicolumn{4}{c}{\textbf{Success Rate (\%)}} &
\multicolumn{3}{c}{\textbf{Latency (ms)} $\downarrow$} \\
\cmidrule(lr){2-5}\cmidrule(lr){6-8}
& Bowl & Tea & Sorting & \textbf{Avg.}
& Bowl & Tea & Sorting \\
\midrule
Vanilla (100\%)
& \underline{32.0}
& \underline{20.0}
& \textbf{44.0}
& \underline{32.0}
& 120.6
& 123.1
& 125.2 \\

FastV
& 20.0
& 12.0
& 24.0
& 18.7
& \underline{82.6}
& \textbf{82.8}
& \underline{83.7} \\

VLA-ADP
& 28.0
& 14.0
& \underline{36.0}
& 26.0
& 89.4
& 91.1
& 93.2 \\

\textbf{PCP}
& \textbf{36.0}\pcpgain
& \textbf{28.0}\pcpgain
& \textbf{44.0}
& \textbf{36.0}\pcpgain
& \textbf{81.5}\,(1.48$\times$)
& \underline{83.7}\,(1.47$\times$)
& \textbf{83.3}\,(1.50$\times$) \\
\bottomrule[1.2pt]
\end{tabular}
}

\vspace{5pt}

\textbf{(b) Bread-Long robustness.}

\vspace{2pt}
\setlength{\tabcolsep}{1.5pt}
\begin{tabular*}{\columnwidth}{
    @{\extracolsep{\fill}} l cccccc
}
\toprule[1.2pt]
\textbf{Method}
& Shift
& Rot.
& Color
& Occ.
& Erase
& \textbf{Avg.} \\
\midrule
Vanilla ($\pi_{0.5}$)
& 30.0
& 45.0
& 35.0
& 60.0
& 55.0
& 45.0 \\

FastV
& 25.0
& 30.0
& 25.0
& 45.0
& 40.0
& 33.0 \\

VLA-ADP
& 25.0
& 35.0
& 30.0
& 60.0
& 50.0
& 40.0 \\

\textbf{PCP (Ours)}
& 40.0\pcpgain
& 45.0
& 50.0\pcpgain
& 70.0\pcpgain
& 65.0\pcpgain
& 54.0\pcpgain \\
\bottomrule[1.2pt]
\end{tabular*}

\caption{\textbf{Real-world evaluation.}
(a) Success rate and latency on three tasks.
(b) Bread-Long success rate under visual perturbations.
Bold and underlined values denote the best and second-best results;
\pcpgain denotes improvement over Vanilla.}
\label{tab:real_world_experiments}
\end{table}

\begin{figure}[!t]
\centering
\includegraphics[width=\columnwidth]{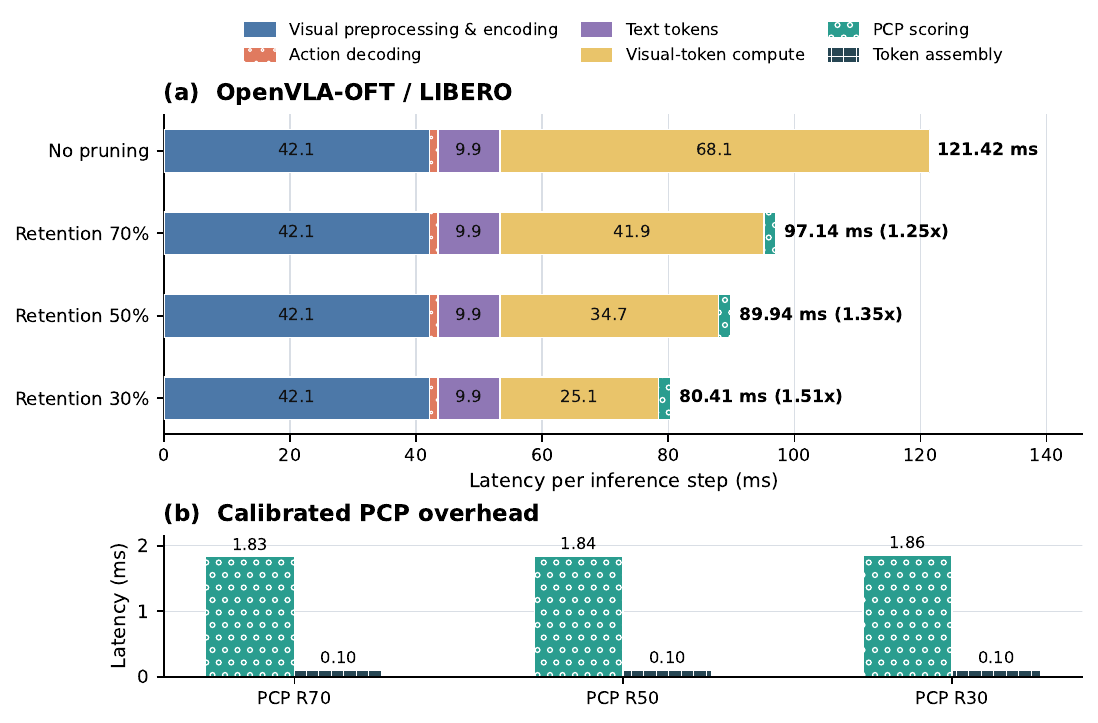}
\caption{\textbf{OpenVLA-OFT latency breakdown.}}
\label{fig:latency_breakdown}
\end{figure}

\subsection{Latency Analysis}
Fig.~\ref{fig:latency_breakdown} verifies that physical-consistency scoring does not erase the benefit of pruning. The complete PCP path, including prior construction, covariance interaction, ranking, and token assembly, costs only $1.93$--$1.96$\,ms across the reported budgets. This overhead is substantially smaller than the backbone computation removed by hard pruning, yielding a measured $1.51\times$ end-to-end speedup at $30\%$ retention. The robustness gains therefore accompany a net latency reduction rather than only a theoretical decrease in token count.

\section{Conclusion}
We presented PCP, a training-free visual token pruning framework that grounds token selection in semantic relevance, spatiotemporal dynamics, and continuous robot actions. Multi-order covariance interaction and action-path protection maintain closed-loop performance comparable to the unpruned policy while substantially reducing inference latency under the evaluated settings. Experiments on LIBERO, CALVIN, and real-world tasks demonstrate that physical consistency provides a practical principle for efficient and robust embodied-model inference.  





\bibliography{arxiv_references}


\end{document}